\pdfoutput=1
\documentclass[pdflatex,sn-mathphys-num]{sn-jnl}

\usepackage{graphicx}
\usepackage{amsmath,amssymb}
\usepackage{booktabs,makecell,array,multirow}
\usepackage{xurl}

\newcommand{\gt}{\textgreater{}}
\newlength{\tblwidth}

\begin{document}
\setlength{\tblwidth}{\textwidth}
\ifdefined\hypersetup\hypersetup{hidelinks}\fi
\renewcommand{\floatpagefraction}{0.9}
\renewcommand{\topfraction}{0.95}
\renewcommand{\bottomfraction}{0.9}
\renewcommand{\textfraction}{0.05}
\setcounter{topnumber}{3}
\setcounter{bottomnumber}{2}
\setcounter{totalnumber}{5}

\title[Rare failure codes by classifier and language model agreement]{Coding rare failure modes in field reports when a fine-tuned classifier and a large language model agree}

\author*[1]{\fnm{Jongkwan} \sur{Choi}}\email{jk-choi@yonsei.ac.kr}

\affil*[1]{\orgdiv{Department of Industrial Engineering}, \orgname{Yonsei University}, \orgaddress{\city{Seoul}, \postcode{03722}, \country{Republic of Korea}}}

\abstract{Failures are counted by mode from codes on field reports, and a fine-tuned classifier seldom assigns the codes of rare failure modes. A large language model (LLM) given the code list can name rare codes without training reports, but also places them on many other reports. We propose an agreement rule: a rare code is placed only when it is the highest-ranked rare code within the classifier's top five and an LLM that answers without seeing this ranking names it. We test it with two open-weight LLMs on about 1.5 million cleaned medical device and aircraft service difficulty reports, filed from January 2025 to October 2026 under codes seen in training. The rule places 1.4 to 2.4 times as many rare codes correctly as the classifier, without more false placements, with LLM calls on 0.65\% to 3.7\% of reports. It finds more rare failure modes in three of four stream-years, with fewer false alarms in all four. For the reports without a rare code, a selection model that chooses among the coders' candidate codes raises accuracy over the classifier by 0.9 to 3.3 points when the LLM answers every report. Rare codes below the classifier's top five are not placed.}

\keywords{Failure report coding, Rare failure modes, Long-tailed classification, Large language models, Medical device reports, Service difficulty reports}

\maketitle

\section{Introduction}
\label{sec:intro}

Equipment in service fails in ways that tests before release do not reveal, because failure modes that were masked in testing or not anticipated at all often show up first in the field~\cite{meeker1998pitfalls}. Reliability and safety decisions after release therefore rest on field failure reports, such as warranty claims and the reports that manufacturers and operators file with regulators~\cite{oh2001field,wu2002early,fda2025mdr,hunte2024medicaldevice}. Each report describes a failure in free text, and failures can be counted by mode only after the report carries a code that names its failure mode~\cite{fda_problem_codes}. The codes on the reports thus determine which failure modes appear in field statistics and how often each is counted.

Assigning these codes is a large task, since the US Food and Drug Administration (FDA) alone receives more than two million medical device reports a year~\cite{fda2025mdr}. Statistical agencies already code free text with classifiers trained on coded records. The US Bureau of Labor Statistics assigns about 92\% of the codes in its occupational injury survey with such a classifier~\cite{bls2026autocoding}, and classifiers have also been studied for maintenance records, accident and incident reports, and device reports~\cite{usuga2020camembert,mao2027construction,karimidehkordi2025incident,made2026}.

Failure codes are long-tailed~\cite{made2026,lutz2023mwo}. Most reports fall under a few common codes, whereas a new failure mode, the kind that surveillance needs to catch early~\cite{wu2002early}, first appears as a handful of reports~\cite{xu2015assessing}. A classifier trained on long-tailed labels is biased toward the common ones~\cite{li2025windturbine,wang2026railway}, and a fine-tuned language model may not predict a label until the label has enough training examples~\cite{tanzer2022memorisation}. Such a classifier therefore places common codes on most reports of rare failure modes, and these modes are undercounted.

A large language model (LLM) is pre-trained on general text, so when it is given the list of codes it can name a rare code without any training reports of that code. LLM-based coders have scored higher than fine-tuned classifiers on rare codes in clinical coding~\cite{motzfeldt2025clh,eng2026agentic} and, for the strongest LLMs, on the rarest codes of device reports~\cite{made2026}. On the other hand, LLMs assign more codes than are correct~\cite{yang2023llmcodex,yang2026offshore}, and an LLM places rare codes on reports of other failure modes as well. Reports of rare failure modes are a small minority, so even when the LLM places a rare code on a small share of the other reports, these false placements outnumber the correct ones.

Several studies combine a fine-tuned classifier and an LLM by passing to the LLM the inputs on which the classifier is least confident or is predicted to err. On these inputs, the LLM's answer replaces the classifier's~\cite{ma2023filter,emer2026patent,kondadadi2026l2d}, or the two models' probabilities are averaged~\cite{jang2026energyroute}. This design is built to correct the classifier's errors, not the LLM's. On the reports that the LLM answers, its false placements of rare codes are therefore kept together with its correct ones, and the more reports it answers, the more of both are kept.

We propose an agreement rule in which each model checks the other. The LLM names a code for a report without seeing the classifier's ranking, and a rare code is placed only when it is the highest-ranked rare code within the classifier's top five codes and the LLM names it (Fig.~\ref{fig:method}). The classifier's ranking thus checks the rare codes that the LLM names, and the LLM checks the rare codes that the classifier ranks high. For accuracy over all reports, a selection model can be added. It is fitted on coded reports and chooses the code of every report that receives no rare code among the candidate codes of the classifier and the LLM.

We test the method on two report streams with two open-weight LLMs. The streams are medical device reports from the FDA's Manufacturer and User Facility Device Experience (MAUDE) database~\cite{fda_maude} and aircraft service difficulty reports (SDR) from the Federal Aviation Administration (FAA)~\cite{faa_sdrs}. Correct and false placements of rare codes are counted over every cleaned report of 2025 and of January to October 2026 that was filed under a code seen in training. In both streams and both years, and with either LLM, the agreement rule places 1.4 to 2.4 times as many rare codes correctly as the classifier alone, without more false placements. It also finds more rare failure modes than the classifier in three of the four stream-years, with fewer false alarms in all four. With the selection model added, accuracy also rises above that of the classifier and of existing combinations.

The contributions of this paper are as follows.
\begin{enumerate}
\item An agreement rule for rare failure codes, in which the top of the classifier's ranking checks each rare code that an LLM names without seeing that ranking. The LLM is needed only for the small share of reports whose top five codes include a rare code.
\item An error analysis that explains when the agreement of the two models is evidence that a rare code is right. It traces the gain of the rule to the ranks that the classifier gives the filed codes and to the reports on which the LLM errs, and it shows that an LLM shown the classifier's top five makes more false placements.
\item An evaluation that counts correct and false placements of rare codes over every report of two test years in two report streams. It compares the rule with long-tail corrections of the classifier and with existing combinations of a classifier and an LLM, and shows that a selection model added to the rule also raises the accuracy over all reports.
\end{enumerate}

\section{Related work}
\label{sec:related}

\subsection{Coding of failure and maintenance text}

Maintenance and failure records are short technical texts, and turning them into coded data is the first step of reliability analysis on them~\cite{brundage2021tlp,xu2025faultlog}. Fine-tuned language models classify maintenance records~\cite{usuga2020camembert}, as earlier text classifiers did for aviation safety reports~\cite{zhou2022aircraftrisk}. Coded work orders yield reliability indicators such as failure rates~\cite{lutz2023mwo,mesquita2027maintenance,shobanke2026infusion}. Classifiers identify pilot failures in aviation accident reports~\cite{ress2026pilot} and assign failure mechanisms to maintenance records~\cite{bhardwaj2025umec}, and a clustering procedure groups railway maintenance reports and picks out rare events~\cite{valcamonico2025ress}.

Coded field reports also feed the surveillance of products after release. Analysis of warranty data can give early warning that a product behaves abnormally and information on failure modes for design changes~\cite{wu2013warranty}, and cusum procedures monitor warranty claims to detect changes in claim rates as soon as possible~\cite{lawless2012cusum}. The FDA mines spontaneous device reports for product-event combinations reported more often than expected, and its tools work best when events are recorded in standard terms~\cite{duggirala2016datamining}.

Prompted and fine-tuned language models have been applied to failure-mode coding of maintenance work orders and of medical device reports. Stewart et al.~\cite{stewart2023fmc} compare a trained text classifier with prompted and fine-tuned GPT-3.5 for coding work-order observations into ISO 14224 failure modes. On FDA device reports, the MADE benchmark compares more than 20 fine-tuned and prompted models under a temporal split. Large reasoning models raise the scores on the rarest codes, while small fine-tuned models are the strongest overall~\cite{made2026}. On a curated set of MAUDE reports, an open-weight LLM agrees with the reference codes much less at the finest level of the hierarchy of the International Medical Device Regulators Forum than at its top level~\cite{muaz2026imdrf}. In these studies each model codes the reports on its own, and only some of them report the rare codes separately. We combine a fine-tuned classifier with an LLM for the rare codes.

\subsection{Rare codes and language models}

Several corrections exist for classifiers trained on long-tailed labels~\cite{zhuang2026aviation,li2026aviationrisk,tian2024imbalance}. A class-balanced loss weights each label inversely to its effective number of samples~\cite{cui2019classbalanced}, and logit adjustment shifts the scores by the label frequencies~\cite{menon2021logit}. Clinical coding has the same long tail. Most of its several thousand diagnosis codes are rare, and fine-tuned coders do not predict many of the rare ones correctly even once~\cite{edin2023icd}.

In clinical coding, an LLM-based coder does best on rare codes and fine-tuned classifiers lead on common ones~\cite{motzfeldt2025clh}. A test stratified by code rarity finds the same split for the strongest LLM systems, but no system is best in every stratum~\cite{eng2026agentic}. On patents, few-shot LLMs beat a standard fine-tuned classifier on macro-F1, the F1 score averaged over labels, but lose to a classifier trained for the long tail~\cite{emer2026patent}.

GPT-4 predicts more codes of the International Classification of Diseases (ICD) than apply~\cite{yang2023llmcodex}, and LLMs that generate ICD-10 codes on their own reach 1.5\% to 34.6\% precision~\cite{akkhawatthanakun2026icd}. LLM-based coders thus find rare codes that fine-tuned classifiers miss, but they also assign codes that do not apply, so a rare code that an LLM names needs a check before it is placed.

\subsection{Combinations of a fine-tuned classifier and an LLM}

A cascade answers with a cheaper model first and calls a costlier model only when a check of the first answer fails~\cite{chen2023frugalgpt}. In classification, filter-then-rerank sends the inputs on which a fine-tuned model is least confident to an LLM, which picks among the model's top three labels~\cite{ma2023filter}. On patents, the most uncertain predictions of a fine-tuned classifier go to a fine-tuned LLM that sees the classifier's top candidates and replaces the classifier's answer~\cite{emer2026patent}. EnergyRoute sends the fifth of the inputs on which its classifier is least confident to an LLM that is shown candidate labels and retrieved examples, and it averages the LLM's probabilities with the classifier's~\cite{jang2026energyroute}. L2D-Clinical learns from the classifier's uncertainty when to defer to a few-shot LLM~\cite{kondadadi2026l2d}. In these four combinations the LLM's output decides or shifts the label of the inputs that it receives, and in the first three the LLM is shown the classifier's candidates before it answers.

Other combinations call the LLM on every input or treat rare codes apart. SuperICL shows the LLM the small model's predicted label and confidence for every input and lets the LLM give the final label~\cite{xu2024supericl}. In educational dialogue coding, low-confidence or rare-code predictions of a fine-tuned classifier go to a human expert, who decides with an LLM's suggested codes at hand~\cite{li2026lak}. There, a rare code is checked by a person rather than by a second model.

\subsection{Agreement as a check}
\label{sec:agreement}

In reliability engineering, a decision can rest on a vote between channels of different design~\cite{wen2025nversion}. Building the channels by different methods can lower the chance that both fail on the same demand~\cite{littlewood1989coincident}, although separately built channels still fail together more often than independence predicts~\cite{knight1986independence}.

In machine learning, the agreement of separately trained models mostly decides which labels to learn from. Co-training trains one model on each of two views of the data and lets each label unlabelled examples for the other~\cite{blum1998cotraining}, and tri-training labels an example for one classifier when the other two agree~\cite{zhou2005tritraining}. Consensus filters, which remove a training label only when all filters reject it, discard fewer good labels than majority votes but keep more bad ones~\cite{brodley1999mislabeled}, and for long-tailed data CARE asks for stricter agreement on tail classes than on head classes~\cite{li2026care}.

With LLMs, agreement is also used when labels are assigned. An LLM checks a production classifier's top answer or picks from its top five in place of human annotators~\cite{tsymbalov2025validation}, revises the named-entity predictions of a trained model~\cite{kim2024verifiner}, or accepts or rejects each candidate code of a fine-tuned coder, which is more precise than the same LLM generating codes itself~\cite{akkhawatthanakun2026icd}. Other work treats the agreement of two models as evidence that a label is right~\cite{chen2027qualityrecords}, lets several LLM analysts vote on a label~\cite{yang2027complaints}, or raises a fact's confidence when an LLM second coder agrees with rule-based extraction~\cite{raj2026plantmemory}. Agreement between LLMs can exceed their agreement with human coders, so model consensus alone does not show that a label is right~\cite{cohn2026agreement}.

Where an LLM checks a classifier when labels are assigned, it is shown the classifier's answer or candidates. In the agreement rule, the LLM names a code without seeing the classifier's ranking, and a rare code is placed only when the LLM names the highest-ranked rare code within the classifier's top five.

\section{Proposed method}
\label{sec:method}

\subsection{Reports and rare codes}
\label{sec:problem}

A report $x$ has a narrative and a filed code $y$, the code that its filer assigned. A coder reads the narrative and returns one of the known codes, the set $\mathcal{C}$ of codes seen in training. A rare code is a known code with one to five training reports, the reports on which the classifier is trained, and $\mathcal{R}$ denotes the set of rare codes. A report filed under a rare code is called a rare report, every other report an ordinary report, and the failure mode that a rare code names a rare mode. A rare code placed on a report is correct when it is the filed code and false otherwise. Reports are counted in the shares in which they are filed, so rare reports are a small minority of the reports that a method codes.

\begin{figure}[!htb]
\centering
\includegraphics[width=\textwidth]{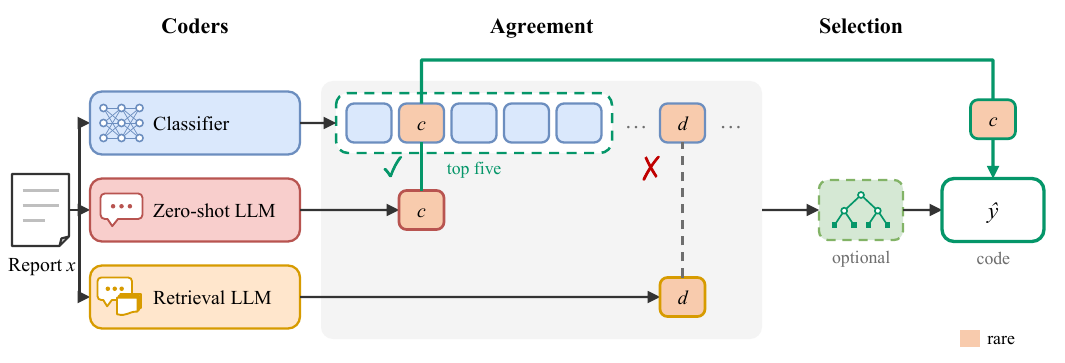}
\caption{Method overview. The top rare code $c$, within the classifier's top five and named by an LLM coder, becomes $\hat{y}$. A rare code $d$ below the top five is not placed. Otherwise the classifier or the selection model gives $\hat{y}$.}
\label{fig:method}
\end{figure}

The method has three coders and the agreement rule, and it places one code $\hat{y}$ on every report (Fig.~\ref{fig:method}). The rule decides whether a report receives a rare code. Every other report receives a code that is not rare. By default it is the classifier's most probable code that is not rare, and with the optional selection model it is chosen among the candidate codes of the three coders (Section~\ref{sec:selection}).

\subsection{Three coders}
\label{sec:coders}

The classifier is RoBERTa~\cite{liu2019roberta}, a pre-trained language model that we fine-tune on the training reports to predict the filed code. For a report $x$, it gives every code $j$ a probability $p_j(x)$, and the codes ordered by this probability form its ranking. The classifier's top five are the five most probable codes.

The two LLM coders are one LLM prompted in two ways. The zero-shot LLM receives an instruction, the list of known codes and the narrative, and it names one code. The retrieval LLM receives the same prompt with the 10 training reports most similar to the narrative, and their codes, placed before the narrative. We write $a^{\mathrm{zs}}(x)$ and $a^{\mathrm{ret}}(x)$ for the codes that the two LLM coders name. An answer that matches no known code is invalid.

\subsection{The agreement rule}
\label{sec:rule}

For each report, the top rare code is the rare code that the classifier ranks highest,
\begin{equation}
c(x)=\arg\max_{j\in\mathcal{R}}\, p_j(x).
\label{eq:toprare}
\end{equation}
The agreement rule places the top rare code on the report when two conditions hold. The code is within the classifier's top $k$ codes, and the zero-shot LLM or the retrieval LLM names it. With $r_j(x)$ the rank of code $j$ in the classifier's ranking, the code of the report is
\begin{equation}
\hat{y}(x)=
\begin{cases}
c(x), & r_{c(x)}(x)\le k \ \text{and}\ c(x)\in\{a^{\mathrm{zs}}(x),\,a^{\mathrm{ret}}(x)\},\\[2pt]
s(x), & \text{otherwise,}
\end{cases}
\label{eq:rule}
\end{equation}
where $k$ is the depth. We use $k=5$, and Section~\ref{sec:res-ablation} compares it with $k=1$, 3 and 10. The code $s(x)=\arg\max_{j\in\mathcal{C}\setminus\mathcal{R}}\, p_j(x)$ is the classifier's most probable code that is not rare. A rare code that only an LLM coder names, such as $d$ in Fig.~\ref{fig:method}, is therefore not placed, and neither is the classifier's own first answer when it is rare and no LLM coder names it.

The LLM coders answer without seeing the classifier's ranking. The zero-shot LLM also uses no training reports, so its agreement with the classifier is evidence from two separate sources. The depth $k$ sets how strict the classifier's check is, since a smaller $k$ passes fewer of the LLM coders' answers. The rule needs LLM answers only for the shortlist, the reports whose top rare code is within the classifier's top five.

A device report of 2026 reads ``stem had subsided post-operatively.'' The classifier ranks Migration first (5,776 training reports) and Implant subsidence second (4 training reports, a rare code). Since the zero-shot LLM names Implant subsidence, the rule places it, and it is the filed code.

\subsection{Extension: the selection model}
\label{sec:selection}

The rule leaves every report without a rare code to the classifier. For accuracy over all reports, a selection model can choose the code of these reports instead. The candidates of the selection model are the classifier's top five codes, the codes that the two LLM coders name and the codes of the 10 training reports most similar to the narrative. For each candidate, gradient-boosted trees estimate the probability that it is the filed code~\cite{friedman2001greedy}. With the selection model, $s(x)$ is the candidate outside $\mathcal{R}$ with the highest estimated probability. Since $s(x)$ is not rare, the rare placements are the same with and without the selection model.

The inputs describe the candidate and the report. For the candidate, they include the classifier's log-probability and rank, which coders named it, its share among the 10 similar reports and its number of training reports. For the report, they include the classifier's largest probability and the agreement among the coders. For each coder, one more input gives how often the candidate was the filed code when that coder gave its present answer. The selection model is fitted on a random sample of coded reports of another year. It needs an LLM answer for every report, since LLM answers are among its candidates and inputs. It can also be fitted without them, and the LLM is then needed only for the shortlist.

\section{Experimental setup}
\label{sec:setup}

\subsection{Report streams}
\label{sec:datasets}

The device reports come from the FDA's MAUDE files for 2024 to 2026~\cite{fda_maude}. A report can have several event narratives and several device-problem codes, which the filer chooses~\cite{fda_problem_codes}. Every code used in 2024 maps to a path in the hierarchy of device problems of the International Medical Device Regulators Forum (IMDRF)~\cite{fda_problem_codes}. A path runs from a broad problem to a specific one, for example Material Integrity Problem \gt{} Material Deformation \gt{} Material Twisted/Bent, and a coder returns the full path.

After cleaning, each device report has one narrative and one code. We keep the first event narrative and lower-case it. We remove codes that record no identified problem, insufficient information or no fitting code, which name no failure mode, and we keep the reports with exactly one remaining code. Manufacturers file many reports from templates, and 65\% of the single-code reports of 2024 repeat another report's narrative word for word. We compare narratives with their digits masked and keep one report per narrative, so that the same template text does not appear in both training and test reports. We also keep only narratives filed under a single code, and from 2025 and 2026 only those that do not already appear in 2024. A tenth of the device codes, taken evenly across frequencies, is kept apart to test the method on reports of failure modes that no coder has seen (Section~\ref{sec:res-false}), which leaves 424 known codes.

The aircraft reports come from the FAA's Service Difficulty Reporting System~\cite{faa_sdrs}, which has been used for trend analysis of equipment problems in commercial aircraft~\cite{luxhoj1999sdr}. Air carriers and other certificate holders are required to report failures, malfunctions and defects that endanger or may endanger safe operation~\cite{faa_sdrs}. Each report pairs a discrepancy narrative with the condition of the failed part, for example CORRODED or CRACKED, and this part condition is the code. We keep the reports whose condition names a failure and whose narrative is not empty, and a narrative filed more than once is kept only in its earliest report. A tenth of the codes is kept apart in the same way, which leaves 261 known codes.

The classifier is trained on the device reports of 2024 and on the aircraft reports of 2023 and 2024. A balanced training sample, with up to 10 reports of each code and at most half of the code's reports, is held out from this training and used to fit a baseline. About half of the reports of the rare codes in these years are therefore left for training the classifier. The test years are 2025 and 2026, and a test year holds every cleaned report filed under a known code (Table~\ref{tab:data} and Supplementary Fig. S1). The files of 2026 end on 30 October for the device reports and on 22 October for the aircraft reports.

\begin{table}[!htbp]
\caption{The two report streams. Rare reports are given with the number of rare codes that they cover, and the shortlist with its share of the reports of the test year.}
\label{tab:data}
\footnotesize
\begin{tabular*}{\tblwidth}{@{}l@{\extracolsep{\fill}}ccccccc@{}}
\toprule
Stream & \makecell{Codes\\(rare)} & \makecell{Training\\reports} & \makecell{Test\\year} & Reports & \makecell{Rare reports\\(codes)} & \makecell{Rare\\share} & Shortlist \\
\midrule
Device (MAUDE) & 424 (46) & 656,460 & 2025 & 762,360 & 597 (46) & 1 in 1,277 & 4,985 (0.65\%) \\
 & & & 2026 & 661,160 & 552 (43) & 1 in 1,198 & 4,296 (0.65\%) \\
\addlinespace
Aircraft (SDR) & 261 (130) & 86,106 & 2025 & 59,416 & 436 (99) & 1 in 136 & 2,190 (3.69\%) \\
 & & & 2026 & 42,717 & 292 (85) & 1 in 146 & 1,324 (3.10\%) \\
\bottomrule
\end{tabular*}
\end{table}

\subsection{Implementation}
\label{sec:implementation}

Given the size of each stream, we fine-tune RoBERTa-large on the device reports and RoBERTa-base on the aircraft reports, which have about an eighth as many training reports, with a class-balanced loss~\cite{cui2019classbalanced}. Narratives are cut at 192 tokens, which keeps about 95\% of them whole. The LLMs are Qwen3.8-27B and Gemma 4 31B~\cite{qwen2026,gemma2026}, and each run of the method uses one LLM for both LLM coders. The LLMs run with 4-bit weights and greedy decoding through llama.cpp on one graphics card with 24 GB of memory. The similar reports of the retrieval LLM are found by the cosine between term frequency-inverse document frequency (TF-IDF) vectors. The selection model of each test year is fitted on a random sample of 4,000 reports of the other test year. Supplementary Table S1 lists all settings, and the Supplementary material gives the prompts.

\subsection{Compared methods}
\label{sec:baselines}

All methods use the same coder answers. Each coder alone gives one baseline: Classifier, Zero-shot LLM and Retrieval LLM. Two further baselines use the classifier without an LLM. The logit-adjusted classifier uses post-hoc logit adjustment~\cite{menon2021logit} at half strength. It subtracts half the logarithm of each code's share of the training reports from the classifier's log-probability and takes the most probable code. The classifier with a threshold replaces the LLM in the agreement rule by a threshold on the classifier's probability. The top rare code is then placed when it is within the classifier's top five and its probability reaches the threshold.

Four baselines combine the coders. The confidence cascade~\cite{chen2023frugalgpt} is triggered by the classifier's largest probability, as in filter-then-rerank~\cite{ma2023filter}. A report takes an LLM coder's answer when this probability is below a threshold, and the classifier's answer otherwise. The LLM coder and the threshold are chosen for accuracy on the random sample of the other test year. EnergyRoute~\cite{jang2026energyroute} splits the reports by the classifier's energy score, the negative log-sum-exp of its logits. The most confident 40\% keep the classifier's answer, the middle 40\% take a blend of the classifier's probabilities and the code shares of the 10 similar reports, and the least confident 20\% take the retrieval LLM's answer. Supplementary Table S1 lists how our version differs from the original.

Dynamic classifier selection (DCS)~\cite{cruz2018dcs} chooses, for each input, the classifier most likely to be right. Our version fits one model for each coder to estimate whether the coder's answer is right, and it keeps the answer most likely to be right. DCS (balanced fit) is fitted on the balanced training sample, and DCS (natural fit) on the random sample of the other test year, as the selection model is.

Ours is the classifier under the agreement rule. Ours + selection adds the selection model, and Ours + selection without LLM inputs uses the selection model fitted without LLM answers. All three place the same rare codes. The ablation study changes one part of the rule at a time: the depth $k$, the LLM coders that may name the code, and whether the classifier's own rare answers are kept without agreement. In one more variant, the zero-shot LLM is shown the classifier's top five, listed in alphabetical order and without scores, and chooses one of them or none, as the LLM in filter-then-rerank chooses among a fine-tuned model's top labels~\cite{ma2023filter}. The top rare code is then placed when the zero-shot LLM chooses it. To compare the shortlist with a confidence trigger, we also order the reports from the classifier's least confident answer upward, as the confidence cascade does.

\subsection{Evaluation metrics and protocol}
\label{sec:metrics}

We count the correct and the false placements of rare codes over each test year. Precision is the share of placed rare codes that are correct. The classifier answers every report of the year, and the LLM coders answer every shortlisted report. The counts of the classifier, of the classifier with a threshold, of the logit-adjusted classifier and of the agreement rule are therefore exact. For the ablation with the top 10, the LLM coders also answer every report whose top rare code is within the classifier's top 10. The other methods need an LLM answer on every report. We ran the LLM coders on every rare report and on samples of the other reports. A rare code can be placed correctly only on a rare report, so the correct placements of these methods are exact. Their false placements on the other reports are estimated from the samples, with 95\% intervals in Supplementary Tables S2 and S3.

A stream-year is one stream in one test year, and a case is one stream-year with one LLM, which gives eight cases, four with each LLM. Paired differences between two methods are tested with McNemar's exact test~\cite{mcnemar1947}, a two-sided binomial test on the reports on which only one of the two methods is right. The rule and the classifier are compared on the reports that only one of them places correctly, and on those that only one of them places falsely. Accuracy is the share of the random sample that is coded correctly, and differences in accuracy are tested on this sample. Supplementary Table S5 gives macro-F1 on a balanced test with up to 10 reports of each known code.

At the level of failure modes, a rare mode is found in a year when at least one of its reports is placed correctly. A false alarm is a rare code that is placed during the year only on reports filed under other codes. We also count the rare modes found within 90 days of their first filed report of the year, since surveillance needs to catch a new mode early. The correct placements of the rule and of the classifier are also compared by month, by device type (FDA product code) and by aircraft system (chapter of the Air Transport Association numbering).

To describe the false placements, we check whether the narrative contains the keyword of the placed code. The keyword is the word of the code's name that is found in the fewest narratives of the year, matched on its first six letters, with generic words such as problem or device left out. Every rare device code has a keyword, as do 120 and 114 of the 130 rare aircraft codes in 2025 and 2026.

\section{Results}
\label{sec:results}

Tables and figures give the results with both LLMs, and numbers in the text that name no LLM are those with Qwen3.8-27B.

\subsection{Rare codes over a year}
\label{sec:res-year}

\begin{figure}[!htb]
\centering
\includegraphics[width=0.92\textwidth]{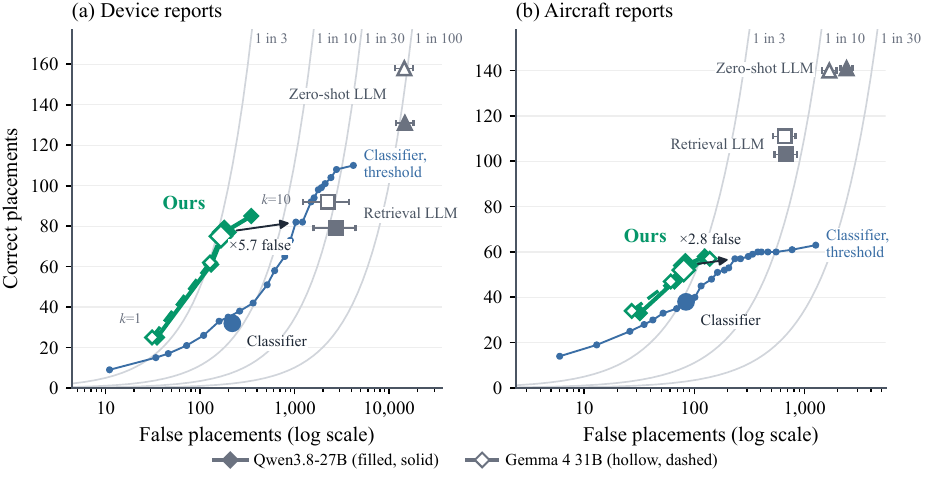}
\caption{Correct and false placements of rare codes in 2026. Large diamonds: Ours with depth $k=5$. Gray curves: equal precision, labeled on each curve. Arrow: the first threshold with as many correct placements as Ours. Bars: 95\% intervals.}
\label{fig:tradeoff}
\end{figure}

Over a whole test year, the agreement rule places more rare codes correctly than the classifier alone, without more false placements (Fig.~\ref{fig:tradeoff} and Table~\ref{tab:rare}). In 2026, correct placements on the device reports rise from 32 to 77, and false placements fall from 219 to 180. On the aircraft reports of that year, correct placements rise from 38 to 54, and false placements stay level. The rule calls an LLM only on the shortlisted reports, which are 0.65\% of the device reports and 3.1\% to 3.7\% of the aircraft reports. On one graphics card, the classifier codes a year of device reports in 11 to 13 minutes, and the LLM coders answer its shortlist in 1.9 to 3.2 hours with either LLM. A year of aircraft reports takes under 20 seconds, and its shortlist 0.4 to 1.1 hours.

The classifier with a threshold does not reach these counts. Among the thresholds with no more false placements than the rule, the best one places 33 rare codes correctly on the device reports of 2026 and 36 on the aircraft reports. To place as many rare codes correctly as the rule, the threshold needs 1,033 false placements on the device reports of 2026 and 233 on the aircraft reports. Over both streams and both years (2025 in Supplementary Fig. S2), this is 2.8 to 5.7 times the false placements of the rule. The logit-adjusted classifier does not reach the counts of the rule either. It places about as many rare codes correctly as the rule, or fewer, and its false placements are 2.6 to 11 times those of the rule.

Of the three coders used alone, the zero-shot LLM places the most rare codes correctly, at the price of many false placements. On the device reports of 2026 it places 131 rare codes correctly and an estimated 14,700 falsely. It names the filed code on fewer than a quarter of the rare reports, and it places a rare code on about 2\% of the ordinary reports, which are about 1,200 times as many as the rare reports.

\begin{table}[!htbp]
\caption{Correct and false placements of rare codes over each test year.}
\label{tab:rare}
\footnotesize
\setlength{\tabcolsep}{3pt}
\begin{tabular*}{\tblwidth}{@{}l@{\extracolsep{\fill}}cccccccc@{}}
\toprule
 & \multicolumn{2}{c}{Device 2025} & \multicolumn{2}{c}{Device 2026} & \multicolumn{2}{c}{Aircraft 2025} & \multicolumn{2}{c}{Aircraft 2026} \\
\cmidrule(lr){2-3}\cmidrule(lr){4-5}\cmidrule(lr){6-7}\cmidrule(l){8-9}
Method & Correct & False & Correct & False & Correct & False & Correct & False \\
\midrule
Classifier & 60 & 236 & 32 & 219 & 58 & 137 & 38 & 84 \\
Classifier, logit-adjusted & 96 & 1,921 & 75 & 1,902 & 76 & 342 & 56 & 219 \\
\addlinespace
\multicolumn{9}{@{}l}{\textit{Qwen3.8-27B}} \\
\quad Zero-shot LLM$^\dagger$ & 201 & 14,500 & 131 & 14,700 & 201 & 3,080 & 141 & 2,400 \\
\quad Retrieval LLM$^\dagger$ & 109 & 1,750 & 79 & 2,730 & 158 & 718 & 103 & 678 \\
\quad Confidence cascade$^\dagger$ & 80 & 978 & 33 & 178 & 145 & 611 & 80 & 324 \\
\quad EnergyRoute$^\dagger$ & 72 & 1,170 & 64 & 1,390 & 114 & 530 & 73 & 477 \\
\quad DCS (balanced fit)$^\dagger$ & 150 & 3,140 & 87 & 4,900 & 196 & 2,780 & 133 & 2,360 \\
\quad DCS (natural fit)$^\dagger$ & 41 & 7 & 27 & 173 & 58 & 51 & 44 & 37 \\
\quad Ours & 94$^{**}$ & 229 & 77$^{**}$ & 180$^{*}$ & 91$^{**}$ & 108$^{*}$ & 54$^{**}$ & 83 \\
\addlinespace
\multicolumn{9}{@{}l}{\textit{Gemma 4 31B}} \\
\quad Zero-shot LLM$^\dagger$ & 165 & 10,400 & 158 & 14,500 & 176 & 1,920 & 140 & 1,680 \\
\quad Retrieval LLM$^\dagger$ & 117 & 2,520 & 92 & 2,240 & 155 & 697 & 111 & 657 \\
\quad Confidence cascade$^\dagger$ & 90 & 1,550 & 36 & 182 & 141 & 590 & 77 & 264 \\
\quad EnergyRoute$^\dagger$ & 80 & 1,740 & 74 & 1,390 & 111 & 476 & 79 & 448 \\
\quad DCS (balanced fit)$^\dagger$ & 148 & 3,650 & 113 & 5,050 & 184 & 1,880 & 138 & 1,700 \\
\quad DCS (natural fit)$^\dagger$ & 38 & 200 & 19 & 1 & 56 & 55 & 44 & 34 \\
\quad Ours & 100$^{**}$ & 233 & 75$^{**}$ & 166$^{**}$ & 85$^{**}$ & 107$^{*}$ & 52$^{**}$ & 80 \\
\bottomrule
\end{tabular*}
\par\smallskip{\footnotesize\raggedright\noindent $^\dagger$False placements estimated from samples of the year, with 95\% intervals in Supplementary Tables S2 and S3. Different from the classifier with $^{*}p<0.05$ and $^{**}p<0.01$ (McNemar's test).\par}
\end{table}

In 2026, none of the four combinations of the coders places as many rare codes correctly as the rule without many more false placements. For example, the confidence cascade places 80 rare codes correctly on the aircraft reports, more than the 54 of the rule, with an estimated four times as many false placements, and DCS (natural fit) places 44, fewer than the rule, with an estimated 37 false placements.

The gain over the classifier repeats in 2025 and with Gemma 4 31B. In all eight cases the rule places significantly more rare codes correctly than the classifier, 1.4 to 2.4 times as many. With both LLMs, it has significantly fewer false placements than the classifier on the device reports of 2026 and the aircraft reports of 2025, by 29 to 53 reports. In the other four cases it has about as many.

The gain appears in most months and across device types and aircraft systems. The rule places at least as many rare codes correctly as the classifier in 41 of the 44 months of both streams and both test years. In both test years, correct placements rise for more device types and aircraft systems than they fall for, for example for 29 device types against 4 in 2026. Without Implant subsidence, which gives 79\% and 62\% of the added correct placements on the device reports of 2025 and 2026, the rule still places 1.2 and 1.7 times as many rare codes correctly as the classifier.

\subsection{Rare failure modes}
\label{sec:res-modes}

\begin{figure}[!htb]
\centering
\includegraphics[width=0.92\textwidth]{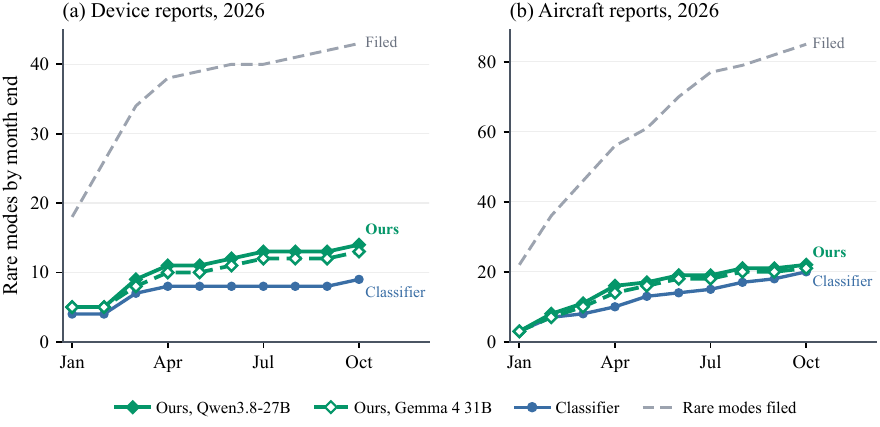}
\caption{Rare modes found by the end of each month of 2026, with the rare modes filed by then.}
\label{fig:modes}
\end{figure}

At the level of failure modes, the rule raises fewer false alarms than the classifier in all four stream-years with either LLM (Table~\ref{tab:modes}). It also finds more rare modes in three of them (Fig.~\ref{fig:modes} shows 2026 by month). Of the 43 rare modes filed on the device reports of 2026, the rule finds 14 and the classifier 9.

\begin{table}[!htbp]
\caption{Rare modes found, those found within 90 days of their first filed report, and false alarms over each test year.}
\label{tab:modes}
\footnotesize
\begin{tabular*}{\tblwidth}{@{}l@{\extracolsep{\fill}}cccc@{}}
\toprule
 & Device 2025 & Device 2026 & Aircraft 2025 & Aircraft 2026 \\
\midrule
\multicolumn{5}{@{}l}{\textit{Rare modes found}} \\
\quad Classifier & 16 & 9 & 22 & 20 \\
\quad Ours, Qwen3.8-27B & 15 & 14 & 29 & 22 \\
\quad Ours, Gemma 4 31B & 16 & 13 & 29 & 21 \\
\addlinespace
\multicolumn{5}{@{}l}{\textit{Found within 90 days}} \\
\quad Classifier & 9 & 8 & 18 & 15 \\
\quad Ours, Qwen3.8-27B & 9 & 11 & 24 & 21 \\
\quad Ours, Gemma 4 31B & 11 & 10 & 24 & 20 \\
\addlinespace
\multicolumn{5}{@{}l}{\textit{False alarms}} \\
\quad Classifier & 18 & 23 & 30 & 27 \\
\quad Ours, Qwen3.8-27B & 9 & 15 & 18 & 24 \\
\quad Ours, Gemma 4 31B & 9 & 15 & 23 & 22 \\
\bottomrule
\end{tabular*}
\par\smallskip{\footnotesize\raggedright\noindent Rare modes filed: 46, 43, 99 and 85.\par}
\end{table}

In the same three stream-years, the rule also finds more rare modes within 90 days of their first filed report. For the modes that both find in these stream-years, the first correct placement of the rule comes earlier for three to seven modes and later for at most one.

Of the distinct rare codes that the rule places in a year, 48\% to 63\% are placed correctly at least once, against 28\% to 47\% for the classifier. Summed over the rare codes, the gap between the placed and the filed count of each code shrinks in all four stream-years, for example from 565 to 477 on the device reports of 2026. With the rule, a reviewer who checks every rare placement reads 2.2 to 3.4 placed reports for each correct one, against 3.2 to 7.8 with the classifier.

\begin{figure}[!htb]
\centering
\includegraphics[width=0.9\textwidth]{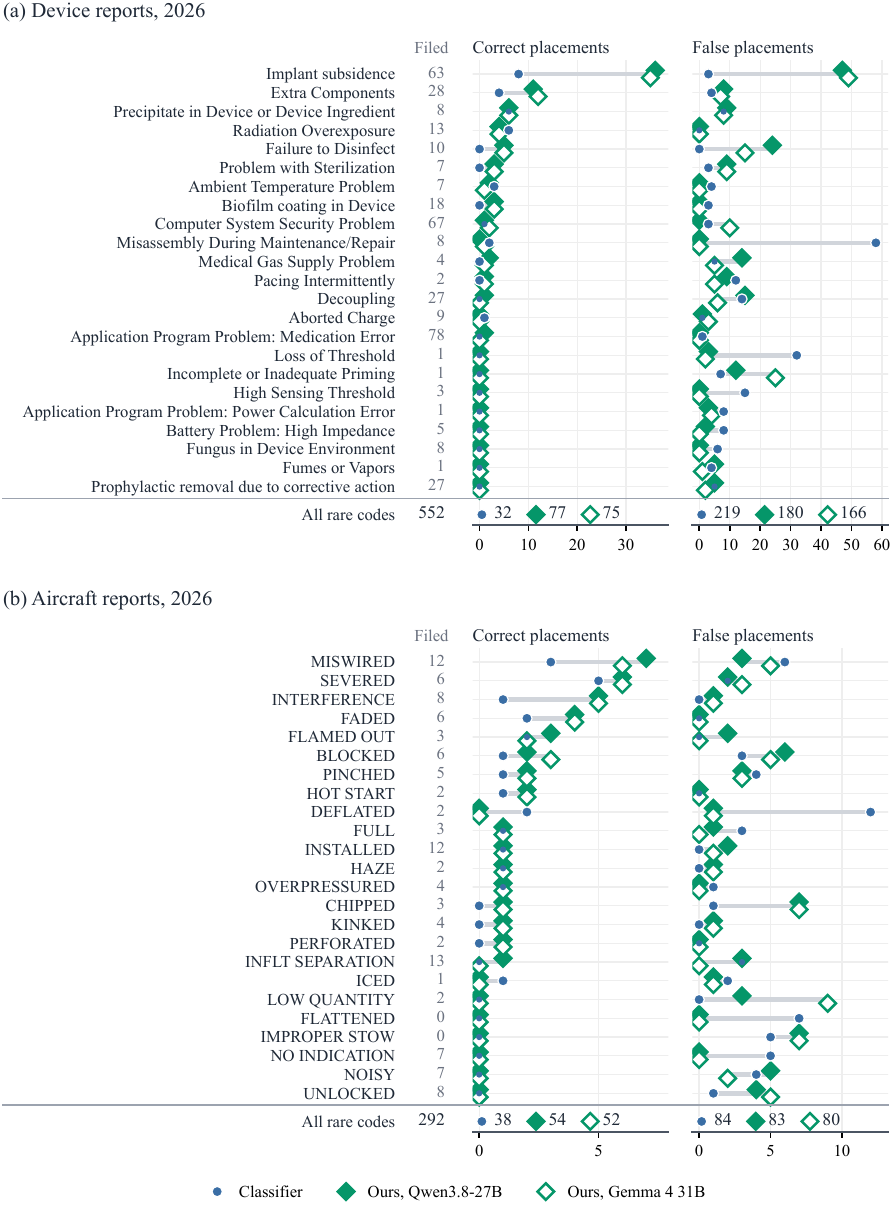}
\caption{Correct and false placements of rare codes in 2026 by the classifier and Ours. Rows: codes on which they differ, placed at least five times or correctly at least once. Filed: reports filed under the code.}
\label{fig:codes}
\end{figure}

The counts of 2026 by rare code are given in Fig.~\ref{fig:codes}. The rule has more correct placements than the classifier for 9 rare device codes and 12 rare aircraft codes, and fewer for 4 and 2. Three device codes carry 105 of the classifier's 219 false placements, and the rule places them falsely on 3 reports. The classifier gives one of them, Misassembly During Maintenance/Repair, as its first answer on 58 reports filed under other codes, 42 of them under Break, and neither LLM coder names it on any of these reports.

\subsection{Why the rule works}
\label{sec:res-errors}

\begin{figure}[!htb]
\centering
\includegraphics[width=0.92\textwidth]{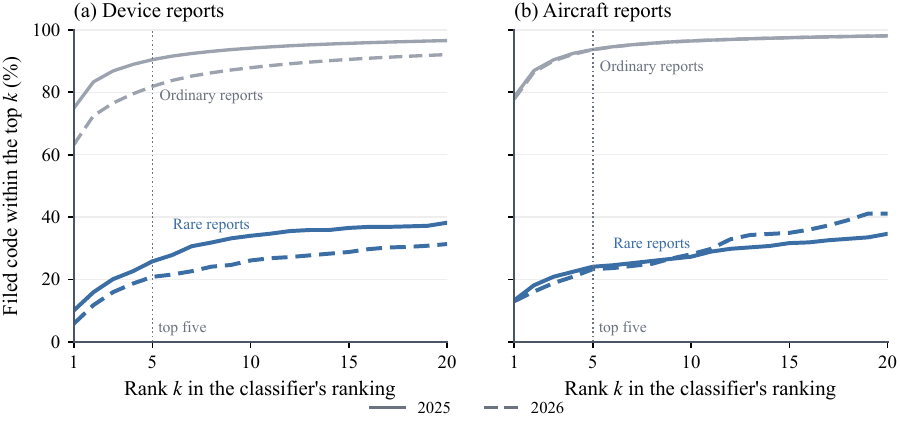}
\caption{Share of reports whose filed code is within the classifier's top $k$ codes, for the rare reports and the ordinary reports of each test year.}
\label{fig:rank}
\end{figure}

The classifier seldom ranks the filed code of a rare report first, but it ranks it within its top five 1.8 to 3.6 times as often (Fig.~\ref{fig:rank}). The filed code is first on 5.8\% to 13.3\% of the rare reports and within the top five on 20.8\% to 25.8\% of them. On the ordinary reports it is first on most and within the top five on more than 80\%. This is the pattern expected of a classifier whose score for a code reflects both how well the narrative fits the code and how often the code occurred in training~\cite{richard1991posterior}.

An LLM coder names the filed code on 143 of the 552 rare device reports of 2026. The rule places the filed code on 77 of them, where the classifier ranks it within its top five. On 65 the classifier ranks the filed code below fifth, and on 1 it ranks another rare code higher. Some codes below the top five belong to failure modes that grow within a year, such as Application Program Problem: Medication Error and Computer System Security Problem (Fig.~\ref{fig:codes}). Medication Error has 2 training reports and 156 filed reports in 2025, and the rule places it correctly on 3 of them. Used alone, the zero-shot LLM names it correctly on a third of its reports in 2025 and on about a tenth in 2026.

The classifier errs toward common codes and the zero-shot LLM toward rare ones (Table~\ref{tab:examples}), but few false rare answers of the LLM coders pass the rule (Table~\ref{tab:mechanism}). Of the rare codes that the zero-shot LLM names correctly, 38\% to 55\% pass, against an estimated 1.1\% to 3.0\% of those it names falsely and 2.9\% to 9.3\% of those that the retrieval LLM names falsely. The same difference appears from the classifier's side. When the top rare code of a shortlisted report is the filed code, the zero-shot LLM names it on 55\% to 87\% of the reports, and otherwise on 3.7\% to 5.8\%.

\begin{table}[!htbp]
\caption{Six reports of 2026, drawn at random for each stream: a correct placement by Ours where the classifier ranks the filed code second to fifth, a false placement, and a rare report that Ours leaves without a rare code.}
\label{tab:examples}
\fontsize{6.5}{8}\selectfont
\setlength{\tabcolsep}{1.5pt}
\begin{tabular*}{\tblwidth}{@{}>{\raggedright\arraybackslash}p{68pt}@{\hspace{3pt}\extracolsep{\fill}}>{\raggedright\arraybackslash}p{48pt}c>{\raggedright\arraybackslash}p{53pt}>{\raggedright\arraybackslash}p{51pt}>{\raggedright\arraybackslash}p{48pt}>{\raggedright\arraybackslash}p{52pt}@{}}
\toprule
 & \multicolumn{2}{c}{Classifier} & & & & \\
\cmidrule(lr){2-3}
\makecell[lb]{Narrative (excerpt)} & \makecell[lb]{First\\answer} & \makecell[cb]{Rank of\\filed code} & \makecell[lb]{Zero-shot\\LLM} & \makecell[lb]{Retrieval\\LLM} & \makecell[lb]{Ours} & \makecell[lb]{Filed\\code} \\
\midrule
\multicolumn{7}{@{}l}{\textit{Device reports}} \\
\ldots{} two patients were observed to have radiographic stem subsidence exceeding approximately 3 mm \ldots & Migration & 3 & Implant subsidence$^\ddagger$ (3) & Implant subsidence$^\ddagger$ (3) & Implant subsidence$^\ddagger$ & Implant subsidence$^\ddagger$ \\ \addlinespace[4pt]
\ldots{} during procedure, the oxygen supply from electronic gas blender egb was temporarely interrupted. no error was displayed \ldots & Gas Output Problem & $>$20 & Medical Gas Supply Problem$^\ddagger$ (2) & Gas Output Problem & Medical Gas Supply Problem$^\ddagger$ & Unexpected Shutdown \\ \addlinespace[4pt]
\ldots{} the patient experienced sound intermittencies with the implanted device since device activation \ldots{} the device was subsequently explanted \ldots & Output Problem & $>$20 & Pacing Intermittently$^\ddagger$ ($>$20) & Output Problem & Output Problem & Intermittent Shock/\allowbreak{}Stimulation$^\ddagger$ \\
\addlinespace
\multicolumn{7}{@{}l}{\textit{Aircraft reports}} \\
on final approach the nr 2 engine experienced a flame out condition \ldots & POWER LOSS & 4 & FLAMED OUT$^\ddagger$ (4) & FLAMED OUT$^\ddagger$ (4) & FLAMED OUT$^\ddagger$ & FLAMED OUT$^\ddagger$ \\ \addlinespace[4pt]
right wing nr 21 l/\allowbreak{}e v/\allowbreak{}c flap exterior surface lsa several areas found chipped \ldots{} lsa damaged areas repaired \ldots & DAMAGED & 1 & CHIPPED$^\ddagger$ (2) & CHIPPED$^\ddagger$ (2) & CHIPPED$^\ddagger$ & DAMAGED \\ \addlinespace[4pt]
nr 1 engine auto shutdown no exceedance noted \ldots{} no faults noted. & SHUTDOWN & $>$20 & AUTO SHUTDOWN$^\ddagger$ ($>$20) & AUTO SHUTDOWN$^\ddagger$ ($>$20) & SHUTDOWN & AUTO SHUTDOWN$^\ddagger$ \\
\bottomrule
\end{tabular*}
\par\smallskip{\footnotesize\raggedright\noindent $^\ddagger$Rare code. Parentheses: rank of an LLM coder's rare answer in the classifier's ranking. The LLM coders use Qwen3.8-27B. Device codes show the last level of their path.\par}
\end{table}

\begin{table}[!htbp]
\caption{Rare answers of the LLM coders that pass the agreement rule, shortlisted reports on which they name the top rare code, and likelihood ratios over each test year.}
\label{tab:mechanism}
\footnotesize
\setlength{\tabcolsep}{1.2pt}
\begin{tabular*}{\tblwidth}{@{}l@{\extracolsep{\fill}}cccccccc@{}}
\toprule
 & \multicolumn{4}{c}{Qwen3.8-27B} & \multicolumn{4}{c}{Gemma 4 31B} \\
\cmidrule(lr){2-5}\cmidrule(l){6-9}
 & \makecell{Device\\2025} & \makecell{Device\\2026} & \makecell{Aircraft\\2025} & \makecell{Aircraft\\2026} & \makecell{Device\\2025} & \makecell{Device\\2026} & \makecell{Aircraft\\2025} & \makecell{Aircraft\\2026} \\
\midrule
\multicolumn{9}{@{}l}{\textit{Rare answers of the LLM coder that pass the rule (\%)}} \\
\quad Zero-shot LLM, correct answers & 41 & 55 & 43 & 38 & 53 & 44 & 45 & 36 \\
\quad Zero-shot LLM, false answers$^\dagger$ & 1.4 & 1.1 & 3.0 & 3.0 & 1.9 & 0.9 & 4.6 & 4.1 \\
\quad Retrieval LLM, correct answers & 55 & 57 & 51 & 47 & 56 & 45 & 49 & 44 \\
\quad Retrieval LLM, false answers$^\dagger$ & 5.7 & 2.9 & 9.3 & 7.7 & 4.9 & 3.5 & 9.3 & 8.1 \\
\addlinespace
\multicolumn{9}{@{}l}{\textit{Shortlisted reports on which the LLM coder names the top rare code (\%)}} \\
\quad Zero-shot LLM, filed under this code & 55 & 65 & 87 & 86 & 58 & 64 & 80 & 81 \\
\quad Zero-shot LLM, filed under another code & 4.3 & 3.7 & 4.4 & 5.8 & 4.1 & 3.2 & 4.3 & 5.4 \\
\quad Retrieval LLM, filed under this code & 40 & 41 & 82 & 76 & 44 & 37 & 77 & 78 \\
\quad Retrieval LLM, filed under another code & 2.0 & 1.9 & 3.2 & 4.1 & 2.6 & 1.9 & 3.1 & 4.2 \\
\addlinespace
\multicolumn{9}{@{}l}{\textit{Likelihood ratio}} \\
\quad Classifier & 324 & 175 & 57 & 66 & 324 & 175 & 57 & 66 \\
\quad Zero-shot LLM alone$^\dagger$ & 18 & 11 & 8.8 & 8.5 & 20 & 13 & 12 & 12 \\
\quad Retrieval LLM alone$^\dagger$ & 79 & 35 & 30 & 22 & 59 & 49 & 30 & 25 \\
\quad Ours & \textbf{524} & \textbf{512} & \textbf{114} & \textbf{95} & \textbf{548} & \textbf{541} & \textbf{107} & \textbf{94} \\
\bottomrule
\end{tabular*}
\par\smallskip{\footnotesize\raggedright\noindent $^\dagger$Estimated from samples of the year. The other values are exact. Bold: highest likelihood ratio in each column.\par}
\end{table}

Because rare reports are few, how many placed rare codes are correct depends on how much more often a method places a rare code on a rare report than on an ordinary one. We measure this by the likelihood ratio, the share of rare reports that receive their filed code divided by the share of ordinary reports that receive a rare code. Requiring two positive tests makes a positive result more often correct, by an amount that depends on how the tests' outcomes are associated~\cite{marshall1989combining}. The rule has the highest likelihood ratio in all eight cases, so its placed rare codes are more often correct than those of the classifier or of either LLM coder alone.

\subsection{Ablation study}
\label{sec:res-ablation}

\begin{table}[!htbp]
\caption{Ablation of the agreement rule: correct / false placements over each test year, with precision (\%) in parentheses.}
\label{tab:ablation}
\footnotesize
\setlength{\tabcolsep}{3pt}
\begin{tabular*}{\tblwidth}{@{}l@{\extracolsep{\fill}}cccc@{}}
\toprule
Variant & Device 2025 & Device 2026 & Aircraft 2025 & Aircraft 2026 \\
\midrule
Classifier & 60 / 236 (20) & 32 / 219 (13) & 58 / 137 (30) & 38 / 84 (31) \\
\addlinespace
\multicolumn{5}{@{}l}{\textit{Qwen3.8-27B}} \\
\quad Ours ($k=5$, either LLM coder) & 94 / 229 (29) & 77 / 180 (30) & 91 / 108 (46) & 54 / 83 (39) \\
\quad Classifier's rare answers kept & 115 / 421 (21) & 84 / 364 (19) & 92 / 206 (31) & 59 / 135 (30) \\
\quad Named by the zero-shot LLM only & 83 / 208 (29) & 72 / 155 (32) & 86 / 91 (49) & 54 / 73 (43) \\
\quad Named by the retrieval LLM only & 60 / 99 (38) & 45 / 79 (36) & 81 / 67 (55) & 48 / 52 (48) \\
\quad Named by both LLM coders & 49 / 78 (39) & 40 / 54 (43) & 76 / 50 (60) & 48 / 42 (53) \\
\quad Depth $k=1$ & 39 / 44 (47) & 25 / 35 (42) & 57 / 39 (59) & 33 / 32 (51) \\
\quad Depth $k=3$ & 70 / 162 (30) & 61 / 131 (32) & 81 / 79 (51) & 47 / 66 (42) \\
\quad Depth $k=10$ & 119 / 418 (22) & 85 / 348 (20) & 97 / 169 (36) & 58 / 124 (32) \\
\quad Zero-shot LLM shown the top five & 84 / 227 (27) & 72 / 269 (21) & 86 / 148 (37) & 56 / 113 (33) \\
\addlinespace
\multicolumn{5}{@{}l}{\textit{Gemma 4 31B}} \\
\quad Ours ($k=5$, either LLM coder) & 100 / 233 (30) & 75 / 166 (31) & 85 / 107 (44) & 52 / 80 (39) \\
\quad Classifier's rare answers kept & 119 / 421 (22) & 82 / 354 (19) & 88 / 205 (30) & 56 / 137 (29) \\
\quad Named by the zero-shot LLM only & 88 / 196 (31) & 70 / 136 (34) & 79 / 89 (47) & 51 / 68 (43) \\
\quad Named by the retrieval LLM only & 66 / 124 (35) & 41 / 78 (34) & 76 / 65 (54) & 49 / 53 (48) \\
\quad Named by both LLM coders & 54 / 87 (38) & 36 / 48 (43) & 70 / 47 (60) & 48 / 41 (54) \\
\quad Depth $k=1$ & 41 / 48 (46) & 25 / 31 (45) & 55 / 39 (59) & 34 / 27 (56) \\
\quad Depth $k=3$ & 75 / 164 (31) & 62 / 127 (33) & 76 / 75 (50) & 47 / 61 (44) \\
\quad Depth $k=10$ & -- & -- & 91 / 201 (31) & 57 / 138 (29) \\
\quad Zero-shot LLM shown the top five & 99 / 274 (27) & 82 / 272 (23) & 87 / 163 (35) & 56 / 114 (33) \\
\bottomrule
\end{tabular*}
\par\smallskip{\footnotesize\raggedright\noindent Counts are exact. --: depth $k=10$ with Gemma 4 31B covers the aircraft reports only.\par}
\end{table}

Table~\ref{tab:ablation} gives the rule with one part changed at a time. When the classifier's own rare answers are kept without agreement, about twice as many rare codes are placed falsely. With Qwen3.8-27B, the false placements on the device reports of 2026 rise from 180 to 364, for 7 more correct ones. In the other seven cases they rise by a factor of 1.6 to 2.1. The classifier's first answer is a rare code on 251 device reports of 2026, and 219 of these placements are false.

Requiring both LLM coders raises precision and lowers the number of correct placements, and a larger depth has the opposite effect. With both LLM coders, precision is 39\% to 60\%, but the rule then places 40 rare codes correctly on the device reports of 2026 rather than 77. Restricted to the classifier's top one, the rule places fewer rare codes correctly than the classifier in all eight cases, by 1 to 21. Extended to the top 10, it has more false placements than the classifier, and each correct placement added to those of the top five comes with 8 to 21 false ones.

The rule checks only the top rare code. On 3\% to 16\% of the shortlisted reports, the classifier's top five holds two or more rare codes, and an LLM coder names one of the lower-ranked ones correctly on at most four reports a year.

When the zero-shot LLM is shown the classifier's top five, precision falls in all eight cases against the rule with the zero-shot LLM only. Over the eight cases, correct placements rise by 0 to 12 and false placements by 19 to 136. Answering from the full code list, the zero-shot LLM names the top rare code on 4.8\% to 9.6\% of the shortlisted reports in the eight cases. Shown the top five, it chooses this code on 6.2\% to 12.8\% of them.

A confidence trigger sends fewer rare reports to the LLM than the shortlist does. If the LLM received as many device reports of 2026 as the shortlist holds, taken from the least confident upward, it would see 20 rare reports instead of 121. To see as many rare reports as the shortlist, this order needs about 10 times as many device reports and more than twice as many aircraft reports. The classifier is less confident on the rare reports that it codes wrongly than on most reports, but it still gives its first answer a probability of at least 0.5 on 57\% to 66\% of them, in line with the over-confidence of classifiers trained on long-tailed data~\cite{zhong2021calibration}. Ordinary reports are so numerous that they fill the least confident end of the order.

An order by the energy score that EnergyRoute uses also sends fewer rare device reports than the shortlist, 25 instead of 121 in 2026. On the aircraft reports, it sends about as many rare reports as the shortlist. There the rule differs from EnergyRoute in its check. EnergyRoute keeps the LLM's answer on its highest-energy reports and makes several times as many false placements as the rule.

\subsection{False placements}
\label{sec:res-false}

About half of the rule's false placements carry a code whose keyword appears in the narrative. The keyword appears in 51\% to 57\% of the narratives of the rule's false placements and in 7\% to 30\% of the classifier's. If the same codes were placed on random reports, it would appear in 0.2\% to 1.6\%. On the rule's correct placements it appears in 66\% to 79\%.

Implant subsidence, the code of the example in Section~\ref{sec:rule}, shows how such placements arise. It has 4 training reports and 63 filed reports in 2026. The classifier places it correctly on 8 of them and answers Migration on 42, and it ranks the filed code second to fifth on 28. With the rule, 36 are placed correctly. Of the rule's 47 placements of this code on reports filed under other codes, 32 were filed under Migration, a related code.

Most false placements of the rule on the device reports lie in the same branch of the code hierarchy as the filed code. The placed code and the filed code share their top-level IMDRF branch in 59\% to 63\% of the rule's false placements and in 31\% to 35\% of the classifier's. In 2026 the placed code lies above or below the filed code on one path of the hierarchy in 26\% of the rule's false placements and in 21\% of the classifier's.

The codes kept apart are left out of training and out of the LLMs' code list, so no coder has seen them, and every rare code placed on their reports is false. A year holds about 51,000 to 59,000 device reports and 1,700 to 2,600 aircraft reports under these codes. The rule places a rare code on 14 to 24 of the device reports and the classifier on 18 to 39. On the aircraft reports, the rule places one on 16 to 19 and the classifier on 17.

\subsection{Accuracy with the selection model}
\label{sec:res-accuracy}

The classifier's accuracy on the device reports is 74.8\% in 2025 and 63.6\% in 2026 (Table~\ref{tab:accuracy}). With the selection model added, accuracy is 0.9 to 3.3 percentage points above the classifier with either LLM. The gain is significant in seven of the eight cases. On the device reports of 2026, the gain of 2.2 points corresponds to about 14,500 more reports coded correctly in the year. The agreement rule alone keeps the classifier's accuracy within 0.1 points, since it changes the code of few reports.

\begin{table}[!htbp]
\caption{Accuracy (\%) on the random sample of each test year.}
\label{tab:accuracy}
\footnotesize
\setlength{\tabcolsep}{3pt}
\begin{tabular*}{\tblwidth}{@{}l@{\extracolsep{\fill}}cccc@{}}
\toprule
Method & Device 2025 & Device 2026 & Aircraft 2025 & Aircraft 2026 \\
\midrule
Classifier & 74.8 & 63.6 & 79.9 & 77.7 \\
Classifier, logit-adjusted & 72.0$^{**}$ & 61.4$^{**}$ & 76.1$^{**}$ & 74.1$^{**}$ \\
\addlinespace
\multicolumn{5}{@{}l}{\textit{Qwen3.8-27B}} \\
\quad Zero-shot LLM & 29.6$^{**}$ & 31.4$^{**}$ & 72.3$^{**}$ & 71.7$^{**}$ \\
\quad Retrieval LLM & 70.7$^{**}$ & 62.7 & 79.2 & 77.8 \\
\quad Confidence cascade & 74.2 & 63.7 & 80.4 & 78.3$^{*}$ \\
\quad EnergyRoute & 74.1 & 65.0$^{**}$ & 80.7 & 78.5$^{*}$ \\
\quad DCS (balanced fit) & 72.9$^{**}$ & 63.1 & 76.5$^{**}$ & 74.0$^{**}$ \\
\quad DCS (natural fit) & 75.0 & 65.2$^{**}$ & 81.0$^{**}$ & 79.5$^{**}$ \\
\quad Ours & 74.8 & 63.6 & 79.9 & 77.6 \\
\quad Ours + selection without LLM inputs & \textbf{75.8}$^{**}$ & 64.2$^{*}$ & 81.9$^{**}$ & 79.8$^{**}$ \\
\quad Ours + selection & \textbf{75.8} & \textbf{65.8}$^{**}$ & \textbf{82.8}$^{**}$ & \textbf{80.6}$^{**}$ \\
\addlinespace
\multicolumn{5}{@{}l}{\textit{Gemma 4 31B}} \\
\quad Zero-shot LLM & 34.1$^{**}$ & 34.3$^{**}$ & 73.4$^{**}$ & 72.6$^{**}$ \\
\quad Retrieval LLM & 71.2$^{**}$ & 62.9 & 79.2 & 78.0 \\
\quad Confidence cascade & 74.9 & 63.8 & 80.1 & 78.3$^{*}$ \\
\quad EnergyRoute & 74.2 & 65.1$^{**}$ & 80.5 & 78.8$^{**}$ \\
\quad DCS (balanced fit) & 73.5$^{**}$ & 63.1 & 77.0$^{**}$ & 74.9$^{**}$ \\
\quad DCS (natural fit) & 74.8 & 64.5$^{**}$ & 81.0$^{**}$ & 79.8$^{**}$ \\
\quad Ours & 74.8 & 63.7 & 79.9 & 77.6 \\
\quad Ours + selection without LLM inputs & 75.8$^{**}$ & 64.2$^{*}$ & 81.8$^{**}$ & 79.8$^{**}$ \\
\quad Ours + selection & \textbf{76.1}$^{**}$ & \textbf{65.5}$^{**}$ & \textbf{83.0}$^{**}$ & \textbf{81.0}$^{**}$ \\
\bottomrule
\end{tabular*}
\par\smallskip{\footnotesize\raggedright\noindent Different from the classifier with $^{*}p<0.05$ and $^{**}p<0.01$ (McNemar's test). Bold: highest in each column for each LLM. Differences in the text and Supplementary Table S4 use unrounded accuracies.\par}
\end{table}

The baselines gain less than the selection model does. None of them is more than 2.1 points above the classifier, and DCS (balanced fit) and the logit-adjusted classifier are below it in each case. DCS (balanced fit) falls below it because a model fitted on equal numbers of reports per code gives rare codes a higher prior than a year of reports has. Accuracy with the selection model is also above that of every baseline in each case. All but two of these 64 differences are significant (Supplementary Table S4).

Without its LLM inputs, the selection model still gains 0.5 to 2.1 points over the classifier, a significant gain in all eight cases. In six of the eight cases, the LLM inputs raise accuracy significantly, by a further 0.8 to 1.7 points. With its LLM inputs, the selection model needs both LLM coders on every report, which takes 12 to 20 days for a year of device reports with either LLM.

\section{Discussion}
\label{sec:discussion}

The rule works as a vote between two channels of different design (Section~\ref{sec:agreement}), and models trained in more different ways make less correlated errors~\cite{gontijolopes2022representation,choi2026sps}. The retrieval LLM reads the training reports that the classifier learns from, and a larger share of its false rare answers passes the rule than of the zero-shot LLM's. In the ablation, showing the zero-shot LLM the top five lowers precision with both LLMs.

In practice the agreement rule can run without the selection model, with LLM calls on the shortlist only, and the placed rare codes form a review list. Both LLMs have open weights, so the reports need not leave the organization that holds them.

The method and its evaluation have limitations. The rule does not place a rare code that the classifier ranks below its top five. The evaluation takes the filed code as correct, although codes assigned by different people to the same record often differ~\cite{zhou2022interrater}. The experiments cover two report streams of US regulators, two LLMs and one classifier per stream, and the LLMs may have seen some of the public reports in pre-training~\cite{sainz2023contamination}. Reports also change from year to year, as the classifier's lower accuracy on the device reports of 2026 shows, so the selection model should be refitted on recent coded reports.

\section{Conclusion}
\label{sec:concl}

In two streams of field reports, a fine-tuned classifier undercounted rare failure modes, and an LLM given the code list found more of them at the price of many false placements. This paper proposed an agreement rule that places a rare code only when it is the top rare code within the classifier's top five and an LLM that answers without seeing the classifier's ranking names it. Over two test years, the rule placed 1.4 to 2.4 times as many rare codes correctly as the classifier, without more false placements, and called the LLM on 0.65\% to 3.7\% of the reports. It found more rare failure modes than the classifier in three of the four stream-years, with fewer false alarms in all four. The classifier ranked the filed code of a rare report within its top five 1.8 to 3.6 times as often as first, and few false rare answers of the LLM passed the rule. Added to the rule, a selection model with LLM answers for every report raised accuracy over the classifier by 0.9 to 3.3 points.

A next step is to place rare codes that the classifier ranks below its top five, for example by flagging a rare code that the LLM names on unusually many reports in a month.

\backmatter

\bmhead{Supplementary information}
The supplementary material gives the training and test reports of each code, the settings of all methods, the prompts of the LLM coders, the rare-code placements with 95\% intervals and the differences in accuracy.

\section*{Statements and Declarations}

\bmhead{Funding}
This research did not receive any specific grant from funding agencies in the public, commercial, or not-for-profit sectors.

\bmhead{Competing interests}
The author declares no known competing financial interests or personal relationships that could have appeared to influence the work reported in this paper.

\bmhead{Ethics approval and consent to participate}
Not applicable.

\bmhead{Consent for publication}
Not applicable.

\bmhead{Data and code availability}
The MAUDE and SDR reports are public~\cite{fda_maude,faa_sdrs}. The code, the answers of the LLM coders and the result files are available at \url{https://github.com/jk-choi-yonsei/rare-failure-mode-coding}. The fine-tuned classifiers and their outputs over the test years, several gigabytes in all, are available from the author on request.

\bmhead{Author contribution}
J. Choi: Conceptualization, Methodology, Software, Formal analysis, Investigation, Data curation, Visualization, Writing -- original draft, Writing -- review \& editing.

\setlength{\bibsep}{1pt}
\renewcommand{\bibfont}{\footnotesize}
\bibliography{references}

\end{document}